\documentclass{article}

\usepackage{microtype}
\usepackage{graphicx}
\usepackage{subfigure}
\usepackage{booktabs} %

\usepackage{hyperref}

\usepackage[accepted]{mlsys2025}
\makeatletter
\renewcommand{\Notice@String}{Preprint.}
\makeatother

\usepackage{url,amsthm,amsmath,amssymb,amsfonts}
\usepackage{xcolor}
\usepackage{tikz}
\usepackage{ifthen}
\usepackage{paralist}
\usepackage{rbase}

\newcommand{\ccode}[1]{\texttt{#1}}
\newcommand{\poms}{\texttt{einsum++}}

\newcommand{\lowval}[1]{\textcolor{red}{#1}}

\newcommand{\sm}[1]{\m{\smash{#1}}}
\newcommand{\Fin}{F^{\textrm{in}}}

\newcommand{\Fout}{F^{\textrm{out}}}

\newcommand{\Tout}{T^{\textrm{out}}}

\newtheorem{prop}{Proposition}

\newtheorem{defn}{Definition}

\mlsystitlerunning{einsum++: an optimizing generalized einsum compiler}

\begin{document}

\twocolumn[
\mlsystitle{einsum++: an optimizing generalized einsum compiler}

\mlsyssetsymbol{equal}{*}

\begin{mlsysauthorlist}
\mlsysauthor{Risi Kondor,~ Intertwiner Inc. (\texttt{risi@intertwiner.ai})}{}
\end{mlsysauthorlist}

\mlsyskeywords{Einsum, JIT compilers, equivariant networks}

\vskip 0.3in

\begin{abstract}
The \texttt{einsum} operator, inspired by the Einstein summation convention for tensor contractions,
is widely used in machine learning software to express complicated tensor expressions in a compact way.
In this paper we describe a generalization of this operator to encompass
three more operations that
are critical for equivariant neural networks in particular: convolution, sparse gathers and the Clebsch--Gordan product.
Combining multiple operations in a single einsum expression permits backend optimizations
that can greatly increase performance.
We present an einsum compiler called \poms{} that translates such generalized einsum expressions to
C++ and CUDA in a large number of alternative ways and selects the fastest variant for the given hardware.
\poms{} can be called directly from PyTorch, in which case it functions as a JIT compiler for
generalized einsum expressions.
\end{abstract}

]
\printAffiliationsAndNotice{}

\section{Introduction}

Equivariant neural networks have become the de facto standard %
for modeling physical systems with invariances, such as learning force fields for molecules,
or interactions between proteins and ligands \citep{thomas2018,anderson2019,batzner2022,batatia2022}.
The symmetry groups that these networks are invariant to can range from the 3D translation group \m{\RR^3}
and rotation group \m{\SO(3)} \citep{thomas2018,kondor2018,anderson2019}, through
the Lorentz group \m{\SO(3,1)} for relativistic interactions \citep{bogatskiy2020},
to discrete groups such as the symmetric group \m{\Sn} of permutations \citep{zaheer2017,maron2019,hands2024}.
Equivariant architectures  are also increasingly used in imaging applications, including
steerable networks for medical imaging \citep{cohen2017,winkels2018}.

In addition to the usual tensor algebra operations used in most neural networks, equivariant nets
require one extra type of mathematical operation: the so-called Clebsch--Gordan product
(CG-product) for the given group \citep{kondor2018,anderson2019}. This operation often ends up being the bottleneck,
both in terms of computational speed and the practical difficulty of implementing the network
in frameworks such as PyTorch \citep{paszke2019}, JAX \citep{bradbury2018}, and so on.
There are a few software libraries that do provide group theory specific functionality,
such as the comprehensive E3NN package \citep{geiger2022} or \ccode{GElib}.

A limitation of such libraries however is that they isolate the  group theoretic operations from
the other components of the neural networks.
Indeed, one of the most effective ways of accelerating neural networks, especially on GPUs,
is so-called \emph{operator fusion} \citep{chen2018,vasilache2018},
where multiple successive operations %
are combined into a single computational kernel.
In general, operator fusion is not possible between operations that are implemented by different
numerical libraries.
In addition, the fact that the different components of equivariant nets, such as the CG-product,
graph convolutions (message passing) and ordinary tensor operations are implemented in disparate ways
also makes developing equivariant networks more complicated, the code less transparent,
and more prone to errors.

The fundamental idea behind the present paper is to start with the popular Einstein summation operation
(the ``\ccode{einsum}'' operator \citep{harris2020}) and generalize it to encompass as many of the above neural network
operations as possible. Not only does this provide a clean and compact way of expressing each layer of an
equivariant network, by combining multiple operations into one operator, it also provides an opportunity
for the software to automatically optimize various aspects of the computation itself, such as the ordering
of the operations, the layout of the tensors in memory, and the substitution of optimized operations
(such as GEMM and batched GEMM) for loops.

Modern compilers (including just in time compilers) routinely apply similar code transformations
\citep{chen2018,kjolstad2017}
to optimize the code they generate,
usually driven by a combination of heuristics and complexity computations.
The situation in the case of our generalized einsum operations is complicated by the fact that
generalized einsum operations can involve multiple, fundamentally different types of operations,
at least four or five input tensors and multiple different indices.
In addition, neural networks require generating code for the corresponding backward function as well.
In this regime the number of different ways that an einsum kernel can be expressed in code can be very large.
On the other hand, given that in most equivariant neural networks
the bulk of the computational cost comes from a relatively small number of such kernels executed a very large number of
times, even if the one-time cost of finding the optimal kernel is high, provided the result can be
effectively cached, it can still be a good investment.

For these reasons,
our optimizing einsum compiler called \poms{}
generates code for a large number of ways that a given einsum expression can be computed.
The search is exhaustive over the order of the operations, the layouts of the intermediate tensors and
the BLAS substitutions, and uses a heuristic for part of the loop ordering.
Then, similarly to other adaptive numerical libraries such as FFTW \citep{frigo2005}, it compiles and benchmarks
these implementations, and selects the fastest
for the given input tensor sizes on the given hardware.
The best kernel is  %
saved in a dynamic library
and every subsequent invocation of the same einsum expression with the same input sizes
will use this kernel. In addition to running on the CPU, \poms{} can also generate and benchmark CUDA solutions
to the same problem, which introduces various constraints but also even more opportunities for optimization.

\subsubsection{Contributions}

The first main contribution of our paper is a formalism that incorporates convolutions, message passing
and group theoretic operations into a single einsum expression in a uniform way, so that they can be freely
combined with each other and with ordinary contractions, as described in Section \ref{sec: generalized}.
The second set of contributions are the sequence of algorithms involved in translating such einsum
expressions to C++ and CUDA code, described in Section \ref{sec: method}.
Finally, we empirically evaluate the speedups achievable by \poms{} in Section \ref{sec: experiments}.

\section{Background}\label{sec: background}

In the field of general relativity, the word ``tensor'' is used to refer to multi-dimensional arrays
that transform under a change of coordinate basis in a specific way \citep{mtw1973,carroll2004}.
A distinction is made between covariant indices, appearing in the subscript and contravariant
indices appearing in the superscript,
with the metric tensor \m{g_{\mu\nu}} and its inverse \m{g^{\mu\nu}} converting indices
from one type to the other (lowering and raising, respectively). For example, a second order tensor (matrix) written in
covariant form \m{T_{\alpha\beta}} can be converted to contravariant form by raising each of its
indices with \m{g^{\mu\nu}}:
\begin{equation*}
T^{\gamma\delta}=\sum_{\alpha,\beta} T_{\alpha\beta}\, g^{\alpha\gamma}\, g^{\beta\delta}.
\end{equation*}
The general rule is that, to maintain the theory's invariance under coordinate transformations
(general covariance),
the only admissible way to contract indices is to pair a covariant index with a contravariant
one.\footnote{In general, in multilinear algebra \emph{contraction} over a set of indices refers to
setting the indices equal to each other, multiplying corresponding tensor elements, and then summing.
For example, given two matrices \m{A_{i,j}} and \m{B_{k,\ell}},
contracting over \m{(j,k)} gives the matrix product
\m{C_{i,\ell}=\sum_{j,k} \delta_{j,k}A_{i,j} B_{k,\ell}=\sum_{j}A_{i,j} B_{j,\ell}}.
In the case of a single matrix \m{A_{i,j}}, contracting over \m{(i,j)} just gives the
trace \m{\tr(A)=\sum_{i,j} \delta_{i,j}A_{i,j}=\sum_{i}A_{i,i}}.}
For example, to form a scalar from \m{T_{\alpha\beta}}, we first need to raise one of its
indices with the metric tensor and only then are we allowed to take the trace:
\begin{equation}\label{eq: GR trace}
s=\sum_{\alpha\beta} T_{\alpha\beta}\, g^{\beta\alpha}=
\sum_{\alpha}T_\alpha^{\;\alpha}.\end{equation}
Typical equations in GR are much more complicated, involving multiple different tensors with a combination
of covariant and contravariant indices.

To simplify writing such equations, Albert Einstein introduced the convention \citep{einstein1916}
of simply dropping the summation sign for any index that appears twice on the right hand side
of an equation, once in covariant and once in contravariant form.
In all such cases, contraction is automatically implied,
allowing us, for example, to write \rf{eq: GR trace} as just \m{s\<=T_\alpha^{\;\alpha}}.
This convention has proved so convenient that eventually it was also adopted by other fields that regularly
use higher order tensors, such as quantum chemistry \citep{hirata2003}. What is today commonly referred to as
``Einstein summation notation'' however is actually a generalization of Einstein's original idea: %
\begin{compactenum}[~1.]
\item The notation is regularly applied in contexts where there is no distinction
between covariant and contravariant indices, and the goal is just to simplify the appearance of
complicated tensor equations. %
\item The notation is also extended to contraction over indices that appear more than twice in a given
expression, e.g., %
\[A_{i,j}B_{i,k}C_{i,\ell}:=\sum_{i}A_{i,j}B_{i,k}C_{i,\ell}.\]
\end{compactenum}
\vspace{-2pt}
We adopt two further conventions. The first is standard, but the second, which includes the case of
repeated indices on the left hand side, is not supported by the \texttt{einsum} operators of PyTorch and NumPy:
\begin{compactenum}[~1.]
\item If a given index appears only once in an equation and that is on the right hand side,
then it is interpreted as summation over the given dimension. For example,
\[U_i=A_{i,j}\qquad\textrm{means}\qquad U_i=\sum_{j} A_{i,j}.\]
\item If a given index appears only on the left hand side,
then it is interpreted as broadcasting, for example
\[U_{i,j}=A_{i}\qquad\textrm{means}\qquad U_{i,j}=A_{i}\quad \textrm{for any }j,\vspace{-5pt}\]
and\vspace{-10pt} %
\[U_{i,j,j}=A_{i}\quad\textrm{means}\quad U_{i,j,k}=\begin{cases}~ A_{i}&\Tif~~j\<=k,\\~0&\Totherwise.\end{cases}\]
Note that in this latter case the size of the broadcast dimension must be separately specified, since it is
not implied by the right hand side.
\end{compactenum}
With these extensions, any possible configuration of indices becomes interpretable in an Einstein summation
(for short, \emph{einsum}) expression:
\begin{compactenum}[~(a)]
\item If a given index only appears on one or more tensors on the \emph{right hand side} of the equation then it is
interpreted as a \emph{summation index}. %
\item If a given index appears only on the \emph{left hand side} then it implies \emph{broadcasting}.
\item If a given index appears on both the \emph{left hand side and the right hand side} then it is a
\emph{transfer index} and no special operations are applied to it.
\end{compactenum}
The only restrictions on such generalized einsum expressions are that (i) the left hand side must consist of
only a single tensor; (ii) tensor dimensions indexed by the same symbol must be of the same size.

\subsection{Einsum notation in machine learning}

Tensor expressions with many indices are very common in machine learning,
both in neural networks and in multivariate statistical models.
Software packages such as NumPy \citep{harris2020}, PyTorch \citep{paszke2019} and TensorFlow \citep{abadi2016}
implement Einstein summation notation as an \texttt{einsum} operator,
allowing the user to specify the structure of the operation simply as a string.
The \texttt{opt\_einsum} package \citep{smith2018} additionally optimizes the order of the contractions
in einsum-like expressions.
For example, in PyTorch, the product of two matrices can be computed with \ccode{einsum} as
\begin{equation*}
\texttt{C=torch.einsum(\textquotesingle ij,jk->ik\textquotesingle,A,B)}.
\end{equation*}
Since an einsum expression is a multilinear function of its arguments,
its gradients are again einsum expressions, and the \texttt{einsum} operators of PyTorch and TensorFlow
support backward mode automatic differentiation.
In general, however, the gradient of an einsum expression with respect to one of its arguments is an einsum
expression only if the broadcasting and repeated index conventions above are allowed:
for example, the backward pass of the summation \texttt{ij->i} is the broadcast \texttt{i->ij},
and that of the trace \texttt{ii->} is the embedding \texttt{->ii} of a scalar along the diagonal.

There is also an interesting connection to graph neural networks
\citep{maron2019,thiede2020,hands2024}.
Consider the einsum equation %
\sm{\Fout_{\sseq{a}{k_1}}=\Fin_{\sseq{b}{k_2}}} where \m{\Fout} and \m{\Fin} are tensors of order
\m{k_1} and \m{k_2}, respectively, and each of their dimensions is of the same size \m{n}.
As mentioned above, any way of assigning
\m{r} different einsum indices \m{\sseq{i}{r}} to the \m{k_1\<+k_2} total number of index slots
gives a valid einsum expression, so the total number of distinct expressions
is given by the Bell number \m{B(k_1\<+k_2)}, which is the number of ways that the set
\m{\cbrN{\oneton{k_1\<+k_2}}} can be partitioned into non-empty, disjoint subsets.
In a seminal paper, \citet{maron2019} showed
that the total number of linearly independent permutation equivariant maps from \m{\Fin{}} to \m{\Fout{}}
is similarly \m{B(k_1\<+k_2)} (provided that \m{n\<\geq k_1\<+k_2}).
In fact, these maps are nothing but the possible einsum expressions: the summations, broadcasts and
diagonals that they involve are exactly the operations covered by the conventions above.
The same construction, extended to message passing between overlapping subgraphs, underlies P-tensor networks
\citep{hands2024}.
The simplest special case appears in Deep Sets \citep{zaheer2017}, where both the input and the output are
one dimensional and there are only two possible permutation equivariant maps,
\[\Fout_i=\Fin_i \qquad\textrm{and}\qquad \Fout_i=\sum_{j}\Fin_j\vspace{-5pt}\]
corresponding to the einsum strings \texttt{i->i} and \texttt{j->i}.

\subsection{Computational considerations and the mathematics of higher order tensor products}\label{sec: compu}

Notational convenience is not the only reason to use the \texttt{einsum}
operator in machine learning software.
Because an einsum expression specifies what is to be computed without prescribing how,
numerical libraries and compilers have considerable freedom to optimize its execution,
for example by choosing the order of the contractions \citep{smith2018,gray2021},
by reducing contractions to matrix multiplication \citep{matthews2018},
or by generating code for the entire expression \citep{kjolstad2017,vasilache2018}.

A basic fact about einsum expressions, which follows directly from their definition,
is that regardless of structure
they can all be expressed in a uniform way in terms of the tensor (Kronecker) product of the input tensors.

\begin{prop}\label{prop: Kron}
Consider any einsum expression without repeated indices on the left hand side,
\begin{equation}\label{eq: gen einsum1}
T^{\textrm{out}}_{I_{\textrm{out}}}=T^{(1)}_{I_1}\, T^{(2)}_{I_2} \ldots\, T^{(p)}_{I_p},
\end{equation}
where \m{T^{(1)},\ldots,T^{(p)}} are the input tensors, of orders \m{\sseq{k}{p}},
\m{\sseq{I}{p}} are their multi-indices,
and \m{I_{\textrm{out}}} is the multi-index of the result.
This expression can be computed as
\begin{equation}\label{eq: einsum Kron}
T^{\textrm{out}}_{I_{\textrm{out}}}=
\sum_{\sseq{i}{m}}\brbig{T^{(1)}\otimes\ldots\otimes T^{(p)}}_{I_1\sqcup I_2\sqcup\ldots\sqcup I_p},
\end{equation}
where \m{I_1\sqcup I_2\sqcup\ldots\sqcup I_p} stands for the concatenation of \m{\sseq{I}{p}}
(index slots carrying the same symbol take the same value)
and \m{\sseq{i}{m}} are the \m{m} indices that only feature on the right hand side of \rf{eq: gen einsum1}.
\end{prop}

Since the product tensor has \m{n^{\sum_{i=1}^p k_i}} entries if all dimensions have size \m{n},
which is exponential in \m{\sum_{i=1}^p k_i}, in all but the smallest
cases, actually using \rf{eq: einsum Kron} to compute the expression
would be very wasteful.
Proposition \ref{prop: Kron} is still important though because it makes it clear that,
since the summations over different indices commute and the tensor product is associative,
the contractions can be carried out in any order.

The computational cost of different contraction orders however can be vastly different,
and finding the optimal order is NP-hard \citep{lam1997}.
In addition, there are other degrees of freedom in implementing an einsum expression, such as the layout of the
tensors in memory and the choice of the operations that are substituted for the loops involved in the computation.
Section \ref{sec: method} describes a sequence of algorithms for compiling the possible
implementations of a given einsum expression and benchmarking them to find the fastest on the given hardware.
First, however, in Section \ref{sec: generalized} we describe some further generalizations,
motivated by equivariant neural networks, that make the einsum framework even more expressive.

\section{Generalized Einsum Expressions}\label{sec: generalized}

In this paper we propose a sequence of generalizations of the einsum formalism to various operators
appearing in equivariant neural architectures.
At the formal level, we capture these generalizations by introducing a sequence of
fixed, auxiliary tensors \m{\Ccal^{(1)},\ldots,\Ccal^{(q)}} into the einsum equation \rf{eq: gen einsum1},
as made precise in the following definition.

\renewcommand{\Tout}{T^{\textrm{out}}}
\begin{defn}
Let \m{\Ical=\cbrN{\sseq{i}{r}}} be a set of index symbols and \m{T^{(1)},\ldots,T^{(p)}} a sequence
of tensors. %
Then a generalized einsum equation over \m{T^{(1)},\ldots,T^{(p)}}
is any equation that can be evaluated in the form
\begin{equation}\label{eq: gen einsum}
\Tout_{I_{\textrm{out}}}=\sum_{\Ical\setminus I_{\textrm{out}}} T^{(1)}_{I_1}\ldots T^{(p)}_{I_p}
\Ccal^{(1)}_{J_1}\ldots \Ccal^{(q)}_{J_q},\vspace{-3pt}
\end{equation}
where \m{\sseq{I}{p},\sseq{J}{q},I_{\textrm{out}}} are index-tuples composed of elements of \m{\Ical}
and \m{\Ccal^{(1)},\ldots,\Ccal^{(q)}} are fixed auxiliary tensors.
Further, tensor dimensions indexed by the same symbol must be equal.
The summation is over all symbols that appear on the right hand side of the equation but not the left.
Symbols that appear only on the left hand side are treated as broadcast indices.
\end{defn}

This definition is broad enough to encompass a sequence of special cases relevant to neural networks,
as described below, yet it is still specific enough to be able to treat all of these cases in the same
mathematical framework.

\paragraph{Convolutions.}
Convolutions are one of the fundamental building blocks of modern neural networks, especially
for learning from images.
Convolving\footnote{Strictly speaking, the operation below is a cross-correlation, since it differs from
a convolution by the sign of the index \m{c'}. Following common usage in the neural networks literature,
we nevertheless refer to it as convolution. The difference is immaterial for learned filters.}
some index \m{c} of a tensor \m{T^{(1)}} with an index \m{c'} of another tensor \m{T^{(2)}}
amounts to computing
\begin{equation*}
T^{\textrm{out}}_{\ldots c^\dag \ldots}=\sum_{c'} T^{(1)}_{\ldots c^\dag+c'\ldots} T^{(2)}_{\ldots c' \ldots}\,.
\vspace{-3pt}
\end{equation*}
This operation can be reduced to the form \rf{eq: gen einsum} by defining
\begin{equation*}
\Ccal^{\textrm{conv}}_{c^\dag,c,c'}=
\begin{cases}
~1&\Tif~~ c\<=c^\dag\<+c'\\
~0&\Totherwise,
\end{cases}
\end{equation*}
and using \m{c^\dag} as the output index on the left hand side.
The range of \m{c^\dag} determines the padding of the convolution, and strides and dilations
can be incorporated in the same way by modifying the condition, for example to \m{c\<=s\,c^\dag\<+d\,c'}.

\paragraph{Gather operations.}
The presently most popular paradigm for graph neural networks is the message passing framework \citep{gilmer2017},
where in each layer of the network, each vertex receives inputs only from its neighbors.
Most equivariant networks for point cloud data, for example, molecules,
similarly involve summing the output of neurons from a given region of space.
In tensor terms, all these cases reduce to performing sparse gather/scatter operations
of the form
\begin{equation*}
T^{\textrm{out}}_{\ldots g^\dag \ldots}=\sum_{g:\,(g^\dag,g)\in G} T^{(1)}_{\ldots g\ldots}
\vspace{-3pt}
\end{equation*}
over some appropriate set \m{G} of (output, input) pairs \m{(g^\dag,g)}. %
While PyTorch for example, does offer a \texttt{scatter} operator (also used by \texttt{pytorch-geometric})
sparse operations like this are much less well suited to current
hardware architectures (especially GPUs) than dense tensor operations, so this operation
can easily become a computational bottleneck.
Gather can be incorporated in our einsum framework by setting
\begin{equation*}
\Ccal^{\textrm{gather}}_{g^\dag,g}=
\begin{cases}
~1&\Tif~~ (g^\dag,g)\tin G\\
~0&\Totherwise.
\end{cases}
\end{equation*}
Clearly, in practice the sparse tensor \m{\Ccal^{\textrm{gather}}}, just like \m{\Ccal^{\textrm{conv}}},
is not explicitly materialized; here we are just describing the formal way in which all these
operations can be captured in einsum form.
In \poms{} the operator takes a third index, so that the sum can be multiplied by a feature of the destination node:
\ccode{gather(i,j,k)} computes \m{T_k\<=x_k\sum_{j} m_j}, where the sum runs over all \m{j} with an edge to \m{k}.

\paragraph{The Clebsch--Gordan product.}
To complete the list of computationally critical operations for equivariant neural networks, the
third operator that we decided to add to our einsum framework is the Clebsch--Gordan product for
the rotation group \m{\SO(3)}.
Without attempting to describe the CG-product in detail, we note that it is a group theoretic
operation for combining information related to two different irreducible representations, of orders
\m{\ell_1} and \m{\ell_2}, and produces an output of a third order \m{\ell},
where \m{|\ell_1\<-\ell_2|\<\leq\ell\<\leq\ell_1\<+\ell_2}.
Up to a scalar factor, the CG-product is the only equivariant bilinear map from the \m{\ell_1} and \m{\ell_2}
representations to the \m{\ell} representation, and hence, in one form or another, it appears in almost all
rotation equivariant networks \citep{thomas2018,kondor2018,anderson2019,geiger2022,batzner2022,batatia2022}.
The same construction applies to other groups.
While the \m{C^{\ell_1,\ell_2,\ell}_{m_1,m_2,m}} CG-coefficients involved in the computation
have a somewhat complicated form, they are constants that can be precomputed and reused in all
subsequent CG-product calls (here \m{m_1,m_2} and \m{m} are the indices of the \m{(2\ell_1\<+1)},
\m{(2\ell_2\<+1)} and \m{(2\ell\<+1)} dimensional components of the two input tensors and the output tensor,
and somewhat unusually, their limits are \m{-\ell_1\<\leq m_1\<\leq \ell_1},
\m{-\ell_2\<\leq m_2\<\leq \ell_2} and \m{-\ell\<\leq m\<\leq \ell} ).
Importantly, in the standard (complex) basis the CG-product has a strict sparsity structure whereby
\m{C^{\ell_1,\ell_2,\ell}_{m_1,m_2,m}\<=0} unless \m{m_1\<+m_2\<=m}, which must be exploited for
efficient computation.
Since the shape of the CG-coefficient tensor depends on \m{(\ell_1,\ell_2,\ell)}, in this case there is a
separate auxiliary tensor \m{\Ccal^{\textrm{CG}}_{\ell_1,\ell_2,\ell}} for each combination, with entries
\begin{equation*}
[\Ccal^{\textrm{CG}}_{\ell_1,\ell_2,\ell}]_{m_1,m_2,m}=C^{\ell_1,\ell_2,\ell}_{m_1,m_2,m},
\end{equation*}
which is sparse by the selection rule above.

\paragraph{Combining operations.}
Rather than implementing each of the above operations in isolation,
the true benefit of the generalized einsum operator is that it can combine them in a single
computational kernel. For example, in neural networks for molecular systems it is common to
perform a CG-product at each vertex, send the result as a message to the neighbors and then
multiply with a weight matrix \m{W} \citep{anderson2019,batzner2022,batatia2022}.
In our framework, these three operations can be combined in the single expression
\begin{equation*}
{\small\texttt{ai,j,k,bm->ab;cg(i,j,n=3);gather(n,k,m)}},
\end{equation*}
where the message passing graph is passed to the operator as an additional argument.

\section{The \poms{} einsum JIT compiler}\label{sec: method}

\begin{table*}[t]
\caption{Speedup of \poms{} over \ccode{torch.einsum} on simple einsum expressions on one CPU thread (Apple M4,
Ryzen 9 5900HS, and the Xeon 8358 and Xeon 8468 hosts of the A10 and H100) and on three GPUs, in both forward (Fwd)
and backward (Bwd) mode (float32). Each entry is the PyTorch time divided by the \poms{} time, so values above 1
mean \poms{} is faster. The extent of each index is $n$.
$^\ast$For the H100 and its host CPU, the rows with $n=8,32,128$ come from a pod with a Xeon 8468 host and no
\ccode{opt\_einsum}, and the remaining rows from a different pod with a Xeon 8480+ host and \ccode{opt\_einsum}.}
\label{tab: einsum combined2}
\vskip 0.1in
\begin{center}\begin{small}
\setlength{\tabcolsep}{3pt}
\begin{tabular}{lcrrrrrrrrrrrrrr}
\toprule
 & & \multicolumn{8}{c}{CPU} & \multicolumn{6}{c}{GPU} \\
\cmidrule(lr){3-10}\cmidrule(lr){11-16}
 & & \multicolumn{2}{c}{M4} & \multicolumn{2}{c}{Ryzen 9} & \multicolumn{2}{c}{Xeon 8358} &
 \multicolumn{2}{c}{Xeon 8468$^\ast$}
 & \multicolumn{2}{c}{RTX 3060} & \multicolumn{2}{c}{A10} & \multicolumn{2}{c}{H100} \\
\cmidrule(lr){3-4}\cmidrule(lr){5-6}\cmidrule(lr){7-8}
\cmidrule(lr){9-10}\cmidrule(lr){11-12}\cmidrule(lr){13-14}\cmidrule(lr){15-16}
Expression & $n$ & Fwd & Bwd & Fwd & Bwd & Fwd & Bwd & Fwd & Bwd & Fwd & Bwd & Fwd & Bwd & Fwd & Bwd \\
\midrule
\ccode{ij,jk$\to$ik} & 8 & 1.23 & 1.30 & \lowval{0.23} & 1.54 & 1.24 & 2.03 & 1.08 & 2.00 & \lowval{0.68} & 1.38 &
 0.89 & 1.48 & 0.74 & 1.26 \\
 & 32 & 0.98 & 1.41 & \lowval{0.26} & 1.50 & 1.16 & 1.96 & 0.96 & 1.94 & \lowval{0.69} & 1.44 & 0.87 & 1.51 &
 0.79 & 1.10 \\
 & 128 & 1.18 & 1.16 & 1.11 & 1.61 & 0.99 & 1.17 & 0.92 & 1.41 & \lowval{0.69} & 1.44 & 0.89 & 1.49 & 0.75 &
 1.17 \\
\midrule
\ccode{ij,jk,kl$\to$il} & 8 & 9.69 & 2.37 & 2.53 & 2.42 & 9.18 & 3.10 & 1.62 & 3.17 & 3.53 & 1.95 & 5.09 & 1.76 & 1.01 &
 1.68 \\
 & 32 & 10.86 & 1.75 & 5.57 & 2.03 & 8.79 & 2.84 & 1.69 & 2.58 & 3.36 & 2.00 & 4.86 & 1.76 & 1.14 & 1.42 \\
 & 128 & 4.35 & 1.56 & 2.62 & 1.52 & 2.01 & 1.22 & \lowval{0.57} & 0.73 & 3.32 & 2.02 & 4.93 & 2.02 & 1.17 &
 1.50 \\
\midrule
\ccode{ij,jk,kl,lm$\to$im} & 8 & 14.03 & 3.74 & 2.76 & 3.14 & 11.74 & 4.06 & 2.25 & 4.09 & 4.36 & 2.20 & 5.73 & 2.11 &
 1.41 & 1.38 \\
 & 32 & 13.39 & 2.10 & 5.60 & 2.34 & 11.85 & 3.59 & 1.98 & 3.49 & 2.71 & 2.39 & 5.80 & 2.15 & 1.31 & 1.22 \\
 & 128 & 5.16 & 2.13 & 2.73 & 1.32 & 2.35 & 1.14 & \lowval{0.64} & \lowval{0.67} & 4.13 & 2.35 & 5.99 & 2.41 & 1.20 &
 1.91 \\
\midrule
\ccode{bij,bjk$\to$bik} & 8 & 1.80 & 2.42 & \lowval{0.29} & 1.60 & 1.94 & 2.59 & 0.97 & 1.57 & 0.71 & 1.46 &
 0.91 & 1.60 & 0.81 & 1.35 \\
 & 32 & 3.09 & 1.97 & \lowval{0.43} & \lowval{0.59} & 2.54 & 2.22 & 0.93 & 1.02 & 0.71 & 1.44 & 0.90 & 1.65 &
 0.86 & 1.34 \\
 & 128 & 0.98 & 0.92 & 1.24 & 1.29 & 0.97 & 0.97 & \lowval{0.54} & 0.84 & 0.94 & 0.86 & 0.77 & 1.62 & 0.85 &
 1.32 \\
\midrule
\ccode{ab,bc,bd,de$\to$ace} & 8 & 12.87 & 2.12 & 4.08 & 2.94 & 12.85 & 3.43 & 2.09 & 3.50 & 7.17 & 2.17 & 9.82 & 2.40 &
 2.18 & 1.94 \\
 & 32 & 2.67 & \lowval{0.25} & 3.30 & \lowval{0.31} & 4.37 & \lowval{0.40} & \lowval{0.30} & \lowval{0.29} & 5.75 &
 1.20 & 8.29 & 2.07 & 1.75 & 1.75 \\
 & 128 & 1.20 & \lowval{0.05} & 1.57 & \lowval{0.06} & 1.28 & \lowval{0.04} & \lowval{0.37} & \lowval{0.15} & 1.35 &
 \lowval{0.21} & 3.22 & \lowval{0.15} & 1.35 & \lowval{0.21} \\
\midrule
\ccode{ij,jk,kl,lm$\to$im} & &  &  &  &  &  &  &  &  &  &  &  &  &  &  \\
{\scriptsize i=12, j=16, k=20, l=14, m=10} & 20 & 6.89 & 2.60 & 4.06 & 2.94 & 11.99 & 3.69 & 4.12 & 3.65 & 4.27 & 1.95 &
 6.58 & 2.26 & 5.89 & 2.29 \\
{\scriptsize i=64, j=96, k=80, l=72, m=48} & 96 & 5.37 & 2.47 & 3.62 & 0.86 & 7.07 & 2.00 & 5.53 & 2.32 & 4.20 & 1.95 &
 5.84 & 2.40 & 1.34 & 1.72 \\
{\scriptsize i=192, j=256, k=192, l=128, m=96} & 256 & 3.61 & 1.12 & 1.92 & \lowval{0.48} & 1.72 & 0.91 & 1.59 & 1.10 &
 4.27 & 2.11 & 5.48 & 2.12 & 1.38 & 1.78 \\
\midrule
\ccode{bij,bjk,bkl$\to$bil} & &  &  &  &  &  &  &  &  &  &  &  &  &  &  \\
{\scriptsize b=4, i=12, j=16, k=20, l=10} & 20 & 4.06 & 2.10 & 2.54 & 2.09 & 7.76 & 2.69 & 6.78 & 2.82 & 3.22 & 1.79 &
 5.59 & 2.03 & 1.43 & 2.21 \\
{\scriptsize b=8, i=64, j=96, k=64, l=48} & 96 & 2.98 & 1.25 & 0.81 & \lowval{0.40} & 3.02 & \lowval{0.68} & 1.77 &
 \lowval{0.61} & 4.20 & 1.65 & 5.95 & 1.94 & 2.25 & 1.57 \\
{\scriptsize b=4, i=128, j=256, k=128, l=96} & 256 & 1.68 & 0.97 & 1.36 & \lowval{0.35} & 1.07 & 0.71 & 1.03 & 0.79 &
 1.95 & 1.03 & 4.95 & 1.86 & 1.65 & 2.38 \\
\bottomrule
\end{tabular}\end{small}\end{center}
\end{table*}

The code for evaluating an einsum expression can be optimized along several axes:
\begin{compactenum}[~1.]
\item \emph{The order of the individual contractions.} By Proposition \ref{prop: Kron}, the \m{m!} orders in which
the summations over the \m{m} summation indices can be carried out are all equally valid,
but their computational costs can be very different.
\item \emph{The layout of the tensors in memory.} This refers to the physical layout of each tensor in memory, i.e.,
the \m{k!} different ways that the strides of a tensor with \m{k} indices can be set, depending on the order
in which the logical indices are listed.
This is important both for cache locality, and for deciding
whether a given operation can be converted into a BLAS call.
\item \emph{The ordering of the loops.} If the expression involves \m{r} separate indices,
each of which is looped over, the loops can be ordered in \m{r!} different ways,
which leads to a separate factor of \m{r!} in the number of possible implementations.
\item \emph{The way that loops are nested inside one another.}
When the loop orders over the free indices of subsequent operations partially overlap,
the loops can be nested inside each other in a tree structure.
\item \emph{Which operations are replaced by BLAS or cuBLAS calls.}
Most systems have BLAS and cuBLAS libraries available that are very highly optimized for the hardware.
For so-called level 3 operations such as dense matrix multiplication (GEMM), using the built-in BLAS
is often many times faster than any other way of implementing the operation,
so whenever possible numerical libraries try to lower tensor operations to these calls \citep{dongarra1990}.
\end{compactenum}

If we multiply together all of these different choices, we find that the number of distinct ways in which
a given einsum operation can be implemented is infeasibly large.
In addition, the choices interact with one another, so they cannot be optimized independently:
\begin{compactenum}[~1.]
\item The optimal loop order is closely related to the layout of the tensors, because nearby memory locations
can often be accessed together much faster.
\item If the reduction loops are innermost, the running sum can be kept in a register variable.
On the other hand, making the innermost loop run over the fastest moving index of a given tensor
allows vectorization.
\item The layout also affects the BLAS and cuBLAS substitutions, because indices can only be merged
if they are adjacent in the physical layout, and the innermost indices of these calls must explicitly have stride one.
\item Finally, the order of the operations affects everything else, because it determines what needs to be
multiplied with what in the first place.
\end{compactenum}

On GPUs the situation is even more complicated. In addition to the above choices, we also have to decide
where to put the boundary between the host code and the kernel, and how many separate kernels are needed
to implement a single einsum operation. Specifically:
\begin{compactenum}[~1.]
\item The loop ordering problem is refined by having to decide which loops run on the host,
which ones become ``grid level'' loops, which ones become ``block level'' loops (i.e., GPU threads),
and which ones are explicit register loops inside the kernel itself.
\item This division, combined with the layout, is critical because it also determines how much of the tensors
can fit into the shared memory of an individual streaming multiprocessor.
Accessing shared memory is much faster than reading from and writing to the GPU's global memory (VRAM).
\end{compactenum}
In short, there is an even stronger argument for finely optimizing einsum operations on GPUs than on CPUs.

Clearly no one set of heuristics can capture the full complexity of this problem, and different optimizers
take different approaches to it.
In particular, \texttt{opt\_einsum} \citep{smith2018}, which PyTorch uses as its default einsum optimizer
when it is available, mostly just focuses on the operation ordering problem and reduces all einsum expressions
to a sequence of pre-built batched matrix multiplication and outer tensor product kernels.
The layout is not explicitly optimized over. Rather, when there is a conflict between the layouts demanded
by different BLAS operations, the tensors are simply physically reshaped.
In contrast, other systems \citep{kjolstad2017,vasilache2018,chen2018} attempt to fuse operations
as much as possible and optimize at the level of individual loops.
Another difference between optimizers is whether they decide between the alternatives based on
(1) pure heuristics, (2) computed operation counts, or (3) actual timings of the different variants
on the given hardware, as in FFTW \citep{frigo2005} and the autotuners of
Tensor Comprehensions \citep{vasilache2018} and TVM \citep{chen2018}.

The approach taken by \poms{} is to focus on items 1, 2, 3 and 5 of the above list (the order of the operations,
the layout, the loop ordering and the BLAS substitutions), and within these to be as exhaustive as possible.
In particular, \poms{} explicitly generates C++ or C++/CUDA code for many separate variants:
\begin{compactenum}[~1.]
\item It considers every one of the \m{m!} possible orderings of the operations.
\item For each ordering, it considers all possible layouts of all the intermediate tensors
(the layouts of the inputs and outputs are assumed to be fixed).
\item It considers different options for which pair of loops to put on the inside.
To somewhat reduce the search space, it uses a heuristic for the remaining loops.
\item Whenever a level 3 BLAS or cuBLAS substitution is possible, it considers variants that employ it
as well as variants that use explicit loops.
This is because BLAS calls have their own overhead, so for small dimensions an explicit loop based
contraction can actually be more efficient.
\end{compactenum}
The different variants are generated and timed, the fastest one is selected, and it is then saved in a
shared library. When \poms{} encounters an einsum expression of the same structure again, with exactly the same
tensor dimensions, the optimal variant can be called again very quickly.
While the initial optimization can take on the order of minutes even for relatively simple einsum expressions,
thanks to the fact that the whole library is written in C++ with a focus on efficiency,
retrieving cached variants is very fast.
This is a significant advantage over Python based solutions such as \texttt{opt\_einsum}.

\subsection{Optimizing layout with dynamic programming}\label{sec: layout}

\begin{table*}[t]
\caption{Speedup of \poms{} over a PyTorch implementation of convolution (based on unfolding) on one CPU thread (Apple
M4, Ryzen 9 5900HS, and the Xeon 8358 and Xeon 8470 hosts of the A10 and H100) and on three GPUs, in both forward
(Fwd) and backward (Bwd) mode (float32). Each entry is the PyTorch time divided by the \poms{} time, so values above 1
mean \poms{} is faster. Dashes mark missing results and n/a marks sizes
that are only defined for GPUs. The convolution is over the indices $i,j,k$ in every expression.}
\label{tab: conv combined}
\vskip 0.1in
\begin{center}\begin{small}
\setlength{\tabcolsep}{3pt}
\begin{tabular}{lcrrrrrrrrrrrrrr}
\toprule
 & & \multicolumn{8}{c}{CPU} & \multicolumn{6}{c}{GPU} \\
\cmidrule(lr){3-10}\cmidrule(lr){11-16}
 & & \multicolumn{2}{c}{M4} & \multicolumn{2}{c}{Ryzen 9} & \multicolumn{2}{c}{Xeon 8358} &
 \multicolumn{2}{c}{Xeon 8470}
 & \multicolumn{2}{c}{RTX 3060} & \multicolumn{2}{c}{A10} & \multicolumn{2}{c}{H100} \\
\cmidrule(lr){3-4}\cmidrule(lr){5-6}\cmidrule(lr){7-8}
\cmidrule(lr){9-10}\cmidrule(lr){11-12}\cmidrule(lr){13-14}\cmidrule(lr){15-16}
Expression & Size & Fwd & Bwd & Fwd & Bwd & Fwd & Bwd & Fwd & Bwd & Fwd & Bwd & Fwd & Bwd & Fwd & Bwd \\
\midrule
\ccode{ai,abj$\to$bk} & tiny & 1.13 & 1.97 & \lowval{0.67} & 2.20 & 1.72 & 2.42 & 1.74 & 2.65 & 1.61 & 2.03 & 1.67 &
 2.22 & 0.94 & 1.65 \\
 & small & 1.11 & 1.08 & \lowval{0.43} & 1.97 & 1.74 & 1.66 & 0.96 & 1.80 & 1.64 & 2.01 & 1.66 & 1.94 & 0.92 & 1.39 \\
 & medium & \lowval{0.69} & \lowval{0.04} & \lowval{0.45} & \lowval{0.50} & 0.96 & \lowval{0.13} & \lowval{0.14} &
 \lowval{0.11} & 1.34 & 1.02 & 1.80 & 1.97 & 1.56 & 1.40 \\
 & large & n/a & n/a & n/a & n/a & n/a & n/a & n/a & n/a & 1.18 & \lowval{0.08} & 1.35 & \lowval{0.14} & 0.90 &
 0.81 \\
\midrule
\ccode{bai,abj$\to$bk} & tiny & 1.16 & 1.98 & \lowval{0.46} & 2.14 & 1.66 & 2.25 & 1.54 & 2.31 & 1.58 & 1.70 & 1.67 &
 1.82 & 1.60 & 1.35 \\
 & small & 2.94 & 3.02 & 1.16 & 2.93 & 3.04 & 2.52 & 2.28 & 2.16 & 1.60 & 1.86 & 1.69 & 1.93 & 1.08 & 1.40 \\
 & medium & 6.15 & 1.30 & 12.26 & 16.67 & 5.85 & 5.00 & 11.50 & 2.08 & 3.79 & 3.07 & 2.11 & 1.90 & 2.04 & 2.10 \\
 & large & n/a & n/a & n/a & n/a & n/a & n/a & n/a & n/a & 28.21 & 0.83 & 24.77 & 2.06 & 5.48 & 1.39 \\
\midrule
\ccode{ai,abj,ck$\to$bc} & tiny & 2.03 & 2.57 & 0.97 & 3.05 & 2.76 & 3.20 & 2.63 & 3.30 & 1.49 & 2.44 & 2.55 & 1.52 &
 1.47 & 1.71 \\
 & small & 0.84 & 2.11 & 1.53 & 2.34 & 2.46 & 2.12 & 2.37 & 2.43 & 2.04 & 2.15 & 2.52 & 2.34 & 1.58 & 0.95 \\
 & medium & 1.26 & \lowval{0.06} & \lowval{0.49} & \lowval{0.38} & 0.84 & \lowval{0.14} & \lowval{0.24} &
 \lowval{0.03} & 1.88 & 1.19 & 2.14 & 2.34 & 1.49 & 1.58 \\
 & large & n/a & n/a & n/a & n/a & n/a & n/a & n/a & n/a & 1.20 & \lowval{0.08} & 1.91 & \lowval{0.19} & 1.13 &
 1.02 \\
\midrule
\ccode{ai,abj,bc,ck$\to$ak} & tiny & 2.64 & 2.75 & 0.89 & 3.74 & 3.15 & 3.68 & 3.04 & 3.32 & 2.82 & 3.17 & 3.00 & 2.93 &
 1.16 & 0.97 \\
 & small & 3.83 & 2.99 & 1.35 & 2.42 & 4.34 & 3.56 & 4.34 & 3.65 & 2.92 & 2.73 & 2.95 & 2.90 & 1.64 & 1.87 \\
 & medium & -- & -- & -- & -- & -- & -- & -- & -- & 2.41 & 2.23 & 2.49 & 2.70 & 1.50 & 2.67 \\
 & large & n/a & n/a & n/a & n/a & n/a & n/a & n/a & n/a & \lowval{0.66} & \lowval{0.46} & 0.82 & \lowval{0.56} & 1.18 &
 1.48 \\
\midrule
\ccode{bai,adj,dk$\to$bdk} & tiny & 1.40 & 1.94 & 0.78 & 2.47 & -- & -- & -- & -- & 1.83 & 2.01 & 1.85 & 1.93 & 1.02 &
 1.62 \\
 & small & \lowval{0.52} & \lowval{0.57} & \lowval{0.58} & \lowval{0.63} & -- & -- & -- & -- & 1.87 & 2.09 & 1.86 &
 2.10 & 1.04 & 1.52 \\
 & medium & \lowval{0.09} & -- & -- & -- & -- & -- & -- & -- & \lowval{0.25} & \lowval{0.19} & \lowval{0.29} &
 \lowval{0.16} & 1.26 & 0.79 \\
 & large & n/a & n/a & n/a & n/a & n/a & n/a & n/a & n/a & -- & -- & \lowval{0.18} & -- & \lowval{0.21} & -- \\
\midrule
\ccode{ai,abj,bk,ck$\to$ac} & tiny & 1.08 & 1.99 & 0.87 & 3.60 & 3.06 & 3.55 & 3.15 & 3.85 & 2.52 & 2.94 & 2.89 & 2.45 &
 1.68 & 2.49 \\
 & small & 3.93 & 3.12 & 1.42 & 3.58 & 4.31 & 3.65 & 4.25 & 4.01 & 2.49 & 2.98 & 3.18 & 2.70 & 1.62 & 1.34 \\
 & medium & 0.86 & \lowval{0.67} & 1.00 & \lowval{0.70} & 1.31 & \lowval{0.49} & \lowval{0.66} & \lowval{0.44} & 2.40 &
 2.17 & 2.38 & 1.94 & 1.50 & 1.64 \\
 & large & n/a & n/a & n/a & n/a & n/a & n/a & n/a & n/a & \lowval{0.35} & \lowval{0.25} & 1.26 & \lowval{0.53} & 1.38 &
 1.98 \\
\bottomrule
\end{tabular}\end{small}\end{center}
\end{table*}

For a given ordering of the operations, the computation can be represented as a tree, which we call a \emph{dtree},
whose leaves are the input tensors, whose internal nodes are the individual operations,
and whose root is the output.
The layouts of the input and output tensors are fixed, but the layouts of the intermediate tensors
are free, and trying every combination of them would require a number of evaluations that is the
\emph{product} of the number of layouts of each intermediate tensor.
\poms{} avoids this by finding the optimal layouts with dynamic programming, in two sweeps over the dtree.

In the first sweep, we visit the nodes in the order of the operations, i.e., from the inputs towards the output.
Each node computes the cheapest way in which its output can be produced in every possible layout,
given the costs of computing its own inputs in each of their possible layouts,
which have already been computed by the upstream nodes.
For each layout, the node stores its cost, the layouts that its inputs must be computed in to achieve this cost,
and the implementation of the operation that it uses (for example, a BLAS call or explicit loops).

Once the first sweep reaches the root, the layout of the output is known, since it is fixed, and we can read off
the minimum cost.
The second sweep goes in the opposite direction, from the output back towards the inputs.
Each node, given the layout that has been chosen for its output, looks up what the optimum is for its inputs
and passes these layouts on to its children, and so on, until all the intermediate layouts have been determined.
The total work is then a \emph{sum} over the nodes of the tree of the work of examining each node's layouts,
rather than the product over all nodes.

\subsection{The backward computation}\label{sec: backward}

\begin{table*}[t]
\caption{Speedup of \poms{} over a PyTorch implementation of gather operations (based on \ccode{index\_select} and
\ccode{index\_add\_}) on one CPU thread (Apple M4, Ryzen 9 5900HS, and the Xeon 8358 and Xeon 8468 hosts of the A10
and H100) and on three GPUs, in both forward (Fwd) and backward (Bwd) mode (complex64). Each entry is the PyTorch time
divided by the \poms{} time, so values above 1 mean \poms{} is faster. For each expression the second
line gives the operators: $ij\to k$ is a sparse gather with
indices $i$, $j$ and $k$, $p{*}q\to i$ a convolution, and $ij\to n\!:\!\ell$ a Clebsch--Gordan product producing index
$n$ of type $\ell$.
$^\ast$For the H100 and its host CPU, the tiny and small rows come from a pod with a Xeon 8468 host and no
\ccode{opt\_einsum}, and the medium and large rows from a different pod with a Xeon 8480+ host and
\ccode{opt\_einsum}.}
\label{tab: gather combined}
\vskip 0.1in
\begin{center}\begin{small}
\setlength{\tabcolsep}{2.5pt}
\begin{tabular}{lcrrrrrrrrrrrrrr}
\toprule
 & & \multicolumn{8}{c}{CPU} & \multicolumn{6}{c}{GPU} \\
\cmidrule(lr){3-10}\cmidrule(lr){11-16}
 & & \multicolumn{2}{c}{M4} & \multicolumn{2}{c}{Ryzen 9} & \multicolumn{2}{c}{Xeon 8358} &
 \multicolumn{2}{c}{Xeon 8468$^\ast$}
 & \multicolumn{2}{c}{RTX 3060} & \multicolumn{2}{c}{A10} & \multicolumn{2}{c}{H100} \\
\cmidrule(lr){3-4}\cmidrule(lr){5-6}\cmidrule(lr){7-8}
\cmidrule(lr){9-10}\cmidrule(lr){11-12}\cmidrule(lr){13-14}\cmidrule(lr){15-16}
Expression & Size & Fwd & Bwd & Fwd & Bwd & Fwd & Bwd & Fwd & Bwd & Fwd & Bwd & Fwd & Bwd & Fwd & Bwd \\
\midrule
\ccode{ai,j$\to$ak} & tiny & 1.01 & 1.54 & \lowval{0.56} & 2.02 & 1.48 & 1.93 & 0.97 & 1.94 & 1.29 & 1.75 & 1.52 &
 1.72 & 1.66 & 1.76 \\
{\scriptsize\ccode{ij$\to$k}} & small & 1.01 & 1.54 & \lowval{0.35} & 2.17 & 1.38 & 1.88 & 1.34 & 1.89 & 1.32 & 1.79 &
 1.57 & 1.78 & 1.68 & 1.51 \\
 & medium & 0.72 & 1.39 & \lowval{0.40} & 1.80 & 1.21 & 1.70 & 1.10 & 1.68 & 1.37 & 1.76 & 1.59 & 1.70 & 1.22 &
 1.73 \\
 & large & 0.75 & 1.11 & \lowval{0.36} & 1.77 & 1.03 & 1.53 & 1.00 & 1.48 & 1.39 & 1.80 & 1.50 & 1.70 & 1.65 & 2.70 \\
\midrule
\ccode{ai,j,bk$\to$ab} & tiny & 1.69 & 2.27 & 1.55 & 3.03 & 2.64 & 2.81 & 2.32 & 3.04 & 2.54 & 2.55 & 2.77 & 2.49 &
 2.57 & 2.16 \\
{\scriptsize\ccode{ij$\to$k}} & small & 1.79 & 2.15 & 0.84 & 2.88 & 2.40 & 2.86 & 2.17 & 2.96 & 2.38 & 2.50 & 2.78 &
 2.23 & 2.75 & 2.29 \\
 & medium & 1.23 & 1.30 & 1.10 & 2.24 & 1.53 & 1.93 & 1.14 & 2.10 & 2.49 & 2.45 & 2.67 & 2.47 & 1.29 & 1.68 \\
 & large & 0.96 & 1.30 & 1.47 & 1.96 & 1.24 & 1.74 & 0.72 & 1.75 & 2.50 & 2.46 & 2.57 & 2.37 & 2.73 & 1.80 \\
\midrule
\ccode{ap,q,j,bk$\to$ab} & tiny & 2.64 & 3.12 & 1.38 & 4.08 & 3.26 & 3.43 & 3.24 & 4.12 & 3.60 & 3.38 & 3.64 & 3.13 &
 3.42 & 3.46 \\
{\scriptsize\ccode{p*q$\to$i, ij$\to$k}} & small & 2.69 & 2.93 & 1.93 & 3.50 & 3.34 & 2.62 & 2.86 & 3.67 & 3.50 & 3.38 &
 3.78 & 1.94 & 3.61 & 2.25 \\
 & medium & 1.42 & 2.18 & 1.97 & 2.44 & 1.73 & 1.21 & 1.31 & 2.72 & 2.93 & 3.32 & 3.51 & 3.15 & 1.47 & 1.90 \\
 & large & 1.48 & 1.24 & 1.66 & 1.94 & 1.42 & 1.12 & 1.03 & 1.89 & 2.96 & 3.13 & 3.62 & 3.02 & 1.52 & 3.31 \\
\midrule
\ccode{ai,j,k,bm$\to$ab} & tiny & 8.19 & 3.48 & 3.57 & 4.51 & 10.54 & 3.64 & 3.72 & 4.38 & 7.26 & 3.82 & 9.80 & 3.26 &
 3.65 & 3.03 \\
{\scriptsize\ccode{ij$\to$n:3, nk$\to$m}} & small & 7.91 & 3.53 & 5.51 & 4.03 & 8.99 & 3.24 & 3.34 & 3.82 & 5.73 &
 3.75 & 9.63 & 3.52 & 3.49 & 2.84 \\
 & medium & 3.13 & 1.56 & 4.29 & 2.74 & 4.21 & 1.68 & 5.63 & 3.40 & 6.88 & 3.71 & 9.48 & 3.40 & 2.60 & 1.53 \\
 & large & 2.44 & 1.30 & 3.90 & 2.45 & 1.23 & 1.09 & 2.64 & 2.20 & 5.78 & 3.67 & 8.98 & 3.32 & 7.21 & 2.83 \\
\midrule
\ccode{ai,j,cp,q,mn$\to$ac} & tiny & 6.24 & 3.11 & 4.36 & 4.09 & 10.14 & 3.74 & 3.87 & 4.12 & 6.00 & 3.31 & 7.89 &
 1.82 & 3.44 & 2.18 \\
{\scriptsize\ccode{ij$\to$m, pq$\to$n}} & small & 6.25 & 2.98 & 4.57 & 3.63 & 9.26 & 3.62 & 3.66 & 5.42 & 5.64 & 3.03 &
 7.95 & 2.86 & 3.46 & 2.25 \\
 & medium & 2.67 & 1.49 & 4.99 & 2.39 & 5.41 & 2.53 & 5.17 & 3.02 & 5.81 & 3.01 & 7.66 & 2.72 & 2.23 & 3.10 \\
 & large & 2.00 & 1.10 & 3.40 & 2.12 & 1.70 & 1.75 & 2.97 & 2.26 & 5.76 & 3.00 & 7.47 & 3.04 & 2.13 & 1.61 \\
\bottomrule
\end{tabular}\end{small}\end{center}
\end{table*}

Most deep learning frameworks implement backward mode automatic differentiation by saving the intermediate results
of each computation node during the forward pass, so that they can be reused during the backward pass.
In contrast, \poms{} (similarly to some other einsum implementations) does not save any of the intermediate results.
Instead, it has to recompute most of the forward tensors in the backpropagation phase.
The backward computation is generated from the forward dtree, and it is optimized in the same way as the forward one.
This has the following consequences:
\begin{compactenum}[~1.]
\item The backward phase can be slower.
\item The memory footprint of the network becomes much smaller.
\item Potentially, the advantage of not having to write the intermediate tensors to global memory and read them back
can offset the cost of having to recompute them, so the backward phase can be faster as well.
\end{compactenum}

Despite the structural similarity between the backward and the forward computation (the backward is also an einsum),
it poses a challenge for einsum compilers.
First, it involves roughly twice as many operations, so the number of possible orderings grows
from \m{m!} to \m{(2m)!}.
Second, the backward computation outputs multiple gradients, so the compute graph is no longer a tree.
\poms{} addresses these problems by (a) freezing the optimal ordering found for the forward part,
and just extending it with all possible backward orderings, and (b) after adding the appropriate nodes
for computing each gradient, freezing the layout of the tensors in the graph.
The fact that the backward computation cannot influence the layout of the tensors in the forward computation is
the main reason why in many cases the backward results are weaker than the forward ones.

\section{Related work}

\paragraph{Equivariant network libraries.}
The e3nn package \citep{geiger2022} provides tensor products of irreducible representations
for equivariant networks in PyTorch, and models such as NequIP \citep{batzner2022} and MACE \citep{batatia2022}
are built on such operations.
Earlier, Cormorant \citep{anderson2019} and Clebsch--Gordan nets \citep{kondor2018}
used the Clebsch--Gordan product as the basic nonlinearity of the network.
In all of these the group theoretic operations are implemented as separate kernels,
which prevents them from being fused with the surrounding tensor operations.

\paragraph{Optimizing tensor contractions.}
The order in which the contractions in an einsum expression are carried out can be optimized
with \texttt{opt\_einsum} \citep{smith2018} and, for tensor networks,
with hyper-optimized path finders \citep{gray2021}.
Matthews \citeyearpar{matthews2018} showed how to reduce a contraction to matrix multiplication without
explicit transposition, and the Tensor Contraction Engine \citep{hirata2003}
generates code for the tensor contractions that arise in quantum chemistry.
Since the optimal contraction order is NP-hard to find \citep{lam1997}, these tools rely on
heuristics or on search over a restricted space.

\paragraph{Tensor compilers and autotuning.}
The Tensor Algebra Compiler \citep{kjolstad2017} generates kernels for compound tensor algebra expressions
on dense and sparse tensors.
Tensor Comprehensions \citep{vasilache2018} is closest in spirit to the present work:
it is a just in time compiler for expressions written in a notation close to the mathematics of deep learning,
with an autotuner and a compilation cache.
TVM \citep{chen2018} similarly tunes the implementation of deep learning operators for the target hardware,
and FFTW \citep{frigo2005} pioneered the strategy of benchmarking alternative implementations
to select the best one for a given problem size and machine.

\paragraph{Extended einsum notations.}
Einsum notation has been extended beyond contractions in other work as well.
\texttt{conv\_einsum} \citep{rabbani2024} adds convolutions to einsum strings, chooses the order of convolutions
and contractions with the fewest floating point operations, and carries out each step with PyTorch's
\texttt{einsum} and \texttt{convNd} functions.
EDGE \citep{odemuyiwa2024} extends einsums by user-defined operators, iteration and conditions in order to
express graph algorithms, leaving the implementation to separate tools.
Closest to our work is Insum \citep{won2025}, which writes sparse computations, among them point cloud
convolutions and equivariant tensor products, as einsums with indirect indexing, and lowers each to a fused
gather--einsum--scatter kernel for the GPU through an extended PyTorch compiler.
In contrast, \poms{} searches over the orders in which different operators and contractions can be interleaved,
together with the memory layouts and implementations of each step, by timing candidates on the target
hardware, and generates code for both CPUs and GPUs.

\section{Experimental results}\label{sec: experiments}

\begin{table*}[t!]
\caption{Speedup of \poms{} over \ccode{torch.einsum} with dense Clebsch--Gordan coefficients on one CPU thread (Apple
M4, Ryzen 9 5900HS, and the Xeon 8358 and Xeon 8468 hosts of the A10 and H100) and on three GPUs, in both forward
(Fwd) and backward (Bwd) mode (complex64). Each entry is the PyTorch time divided by the \poms{} time, so values above
1 mean \poms{} is faster. For each expression
the second line gives the Clebsch--Gordan products, where $ij\to m\!:\!\ell$ denotes the product of indices $i$ and
$j$ producing index $m$ of type $\ell$.
$^\ast$For the H100 and its host CPU, the tiny and small rows come from a pod with a Xeon 8468
host and no \ccode{opt\_einsum}, and the medium and large rows from a different pod with a Xeon 8480+ host and
\ccode{opt\_einsum}.}
\label{tab: cg combined}
\vskip 0.1in
\begin{center}\begin{small}
\setlength{\tabcolsep}{2.5pt}
\begin{tabular}{lcrrrrrrrrrrrrrr}
\toprule
 & & \multicolumn{8}{c}{CPU} & \multicolumn{6}{c}{GPU} \\
\cmidrule(lr){3-10}\cmidrule(lr){11-16}
 & & \multicolumn{2}{c}{M4} & \multicolumn{2}{c}{Ryzen 9} & \multicolumn{2}{c}{Xeon 8358} &
 \multicolumn{2}{c}{Xeon 8468$^\ast$}
 & \multicolumn{2}{c}{RTX 3060} & \multicolumn{2}{c}{A10} & \multicolumn{2}{c}{H100} \\
\cmidrule(lr){3-4}\cmidrule(lr){5-6}\cmidrule(lr){7-8}
\cmidrule(lr){9-10}\cmidrule(lr){11-12}\cmidrule(lr){13-14}\cmidrule(lr){15-16}
Expression & Size & Fwd & Bwd & Fwd & Bwd & Fwd & Bwd & Fwd & Bwd & Fwd & Bwd & Fwd & Bwd & Fwd & Bwd \\
\midrule
\ccode{ai,j$\to$am} & tiny & 9.34 & 2.78 & 2.80 & 2.77 & 10.79 & 3.10 & 1.34 & 2.86 & 5.90 & 2.68 & 8.10 & 2.52 & 1.44 &
 2.34 \\
{\scriptsize\ccode{ij$\to$m:1}} & small & 8.89 & 2.53 & 3.10 & 2.99 & 10.91 & 3.04 & 1.80 & 2.95 & 5.85 & 2.76 & 8.45 &
 3.04 & 1.72 & 2.13 \\
 & medium & 6.17 & 2.68 & 9.65 & 2.92 & 9.65 & 2.62 & 6.14 & 3.33 & 4.05 & 2.60 & 8.38 & 2.88 & 2.55 & 2.36 \\
 & large & 6.57 & 2.23 & 2.59 & 3.04 & 9.84 & 2.23 & 8.19 & 3.23 & 5.62 & 2.69 & 8.01 & 2.62 & 7.39 & 2.30 \\
\midrule
\ccode{ai,j$\to$as} & tiny & 8.96 & 2.35 & 4.17 & 2.73 & 10.49 & 3.02 & 1.58 & 2.81 & 5.09 & 2.63 & 7.54 & 2.48 & 1.65 &
 2.13 \\
{\scriptsize\ccode{ij$\to$s:0}} & small & 8.85 & 2.44 & 3.24 & 2.76 & 10.38 & 3.00 & 1.74 & 2.85 & 2.95 & 2.63 & 7.51 &
 2.74 & 1.53 & 2.08 \\
 & medium & 6.57 & 1.91 & 2.39 & 2.75 & 9.88 & 2.69 & 9.29 & 3.24 & 5.18 & 2.61 & 7.75 & 2.69 & 6.49 & 3.18 \\
 & large & 6.13 & 2.01 & 2.64 & 2.82 & 9.83 & 2.30 & 8.78 & 3.35 & 5.14 & 2.59 & 7.32 & 2.67 & 2.64 & 3.00 \\
\midrule
\ccode{ai,j,cm$\to$ac} & tiny & 7.71 & 3.19 & 3.71 & 3.67 & 11.18 & 4.30 & 2.50 & 4.03 & 6.35 & 3.40 & 8.69 & 2.90 &
 2.41 & 2.34 \\
{\scriptsize\ccode{ij$\to$m:1}} & small & 8.25 & 3.47 & 3.60 & 3.57 & 9.53 & 3.66 & 2.47 & 3.69 & 6.33 & 3.32 & 7.84 &
 3.23 & 2.36 & 2.55 \\
 & medium & 3.32 & 1.92 & 4.50 & 3.00 & 8.67 & 2.93 & 7.08 & 4.13 & 6.23 & 3.22 & 8.33 & 2.39 & 3.77 & 2.92 \\
 & large & 2.42 & 1.46 & 5.10 & 3.67 & 2.69 & 2.20 & 3.02 & 3.52 & 6.14 & 3.26 & 8.09 & 3.07 & 2.61 & 2.22 \\
\midrule
\ccode{bai,j$\to$bam} & tiny & 9.13 & 2.94 & 2.73 & 3.15 & 9.12 & 2.84 & 2.38 & 2.99 & 6.12 & 2.90 & 7.72 & 2.33 &
 1.86 & 2.41 \\
{\scriptsize\ccode{ij$\to$m:2}} & small & 6.95 & 2.62 & 3.70 & 2.43 & 2.55 & 1.34 & 1.77 & 2.38 & 5.97 & 2.80 & 8.48 &
 2.74 & 1.92 & 2.73 \\
 & medium & 1.59 & 1.16 & 1.44 & 0.77 & \lowval{0.21} & \lowval{0.20} & 1.49 & 0.71 & 5.96 & \lowval{0.14} & 8.61 &
 \lowval{0.19} & 2.80 & \lowval{0.14} \\
 & large & 1.68 & 1.23 & \lowval{0.60} & \lowval{0.44} & \lowval{0.05} & \lowval{0.13} & 0.72 & \lowval{0.45} & 4.29 &
 \lowval{0.05} & 8.63 & \lowval{0.05} & 6.00 & \lowval{0.07} \\
\midrule
\ccode{ai,j,k$\to$an} & tiny & 14.84 & 3.62 & 19.09 & 4.51 & 17.16 & 4.52 & 4.77 & 4.34 & 10.91 & 4.04 & 7.47 & 3.77 &
 2.11 & 2.87 \\
{\scriptsize\ccode{ij$\to$m:1, mk$\to$n:1}} & small & 14.40 & 3.85 & 5.20 & 4.41 & 16.51 & 4.39 & 3.06 & 4.32 & 10.39 &
 4.03 & 14.20 & 3.66 & 2.76 & 2.04 \\
 & medium & 11.45 & 3.04 & 5.76 & 4.34 & 14.57 & 3.35 & 13.48 & 4.98 & 10.51 & 4.07 & 14.42 & 3.43 & 5.87 & 2.28 \\
 & large & 9.23 & 2.28 & 4.61 & 4.23 & 11.39 & 2.92 & 14.16 & 4.29 & 9.99 & 2.91 & 14.44 & 3.43 & 3.34 & 3.11 \\
\midrule
\ccode{ai,j,k,p$\to$aq} & tiny & 22.31 & 5.85 & 26.39 & 5.59 & 22.33 & 5.17 & 3.89 & 5.76 & 14.92 & 5.03 & 20.00 &
 4.19 & 3.67 & 3.38 \\
{\scriptsize\ccode{ij$\to$m:3, mk$\to$n:4, np$\to$q:2}} & small & 19.63 & 4.64 & 24.50 & 5.25 & 14.15 & 3.80 & 4.17 &
 4.79 & 14.94 & 4.93 & 19.48 & 4.09 & 3.46 & 3.33 \\
 & medium & 8.54 & 3.59 & 13.30 & 4.07 & 5.43 & 1.64 & 14.27 & 3.47 & 14.43 & 4.40 & 19.53 & 4.59 & 4.99 & 3.69 \\
 & large & 7.51 & 2.06 & 12.32 & 3.08 & 2.80 & 1.03 & 9.76 & 2.95 & 7.05 & 3.28 & 19.52 & 4.42 & 6.66 & 3.70 \\
\midrule
\ccode{ai,j,ck,q,mn$\to$ac} & tiny & 18.43 & 4.51 & 6.29 & 5.25 & 12.96 & 3.04 & 2.91 & 5.08 & 13.46 & 4.60 & 17.79 &
 4.21 & 3.19 & 2.75 \\
{\scriptsize\ccode{ij$\to$m:2, kq$\to$n:3}} & small & 17.30 & 4.42 & 9.06 & 4.79 & 14.01 & 4.02 & 4.23 & 6.05 & 10.40 &
 3.92 & 8.01 & 3.52 & 2.54 & 2.50 \\
 & medium & 5.48 & 1.78 & 11.84 & 3.41 & 6.86 & 1.11 & 11.66 & 4.58 & 13.04 & 3.71 & 16.64 & 3.83 & 4.41 & 2.66 \\
 & large & 3.78 & 1.64 & 6.22 & 2.37 & 2.22 & 1.25 & 4.89 & 3.34 & 12.63 & 4.45 & 16.94 & 3.47 & 13.17 & 2.96 \\
\midrule
\ccode{ai,j$\to$am} & tiny & 9.90 & 3.37 & 2.69 & 3.07 & 6.27 & 2.53 & 2.06 & 2.85 & 5.66 & 2.63 & 8.09 & 2.55 & 1.87 &
 2.05 \\
{\scriptsize\ccode{ij$\to$m:14}} & small & 7.82 & 2.65 & 7.67 & 2.46 & 2.76 & 1.39 & 1.56 & 2.31 & 5.63 & 2.65 & 7.91 &
 2.27 & 1.99 & 2.15 \\
 & medium & 2.25 & 1.11 & 3.72 & 1.63 & 0.93 & \lowval{0.61} & 3.34 & 1.54 & 5.59 & 1.74 & 7.65 & 2.46 & 6.08 &
 3.43 \\
 & large & 1.74 & 0.73 & 2.32 & 1.15 & \lowval{0.50} & \lowval{0.23} & 1.85 & 1.10 & 5.62 & 0.99 & 8.10 & 1.37 & 7.40 &
 2.01 \\
\midrule
\ccode{ai,j$\to$an} & tiny & 18.99 & 3.79 & 9.41 & 2.95 & 3.17 & 1.97 & 1.87 & 2.72 & 5.47 & 2.59 & 8.06 & 2.23 & 1.20 &
 2.55 \\
{\scriptsize\ccode{ij$\to$n:20}} & small & 13.92 & 5.30 & 3.96 & 2.29 & 1.77 & 1.04 & 1.85 & 2.27 & 5.72 & 2.65 & 7.35 &
 2.91 & 1.79 & 2.20 \\
 & medium & 1.82 & 1.32 & 2.53 & 1.21 & \lowval{0.60} & \lowval{0.43} & 2.47 & 1.18 & 5.56 & 1.15 & 8.13 & 1.72 & 6.15 &
 3.46 \\
 & large & 1.62 & 0.73 & 1.52 & 0.82 & \lowval{0.32} & \lowval{0.26} & 1.57 & 0.71 & 5.53 & \lowval{0.64} & 8.18 &
 1.78 & 4.55 & 1.62 \\
\midrule
\ccode{bai,j$\to$bam} & tiny & 8.08 & 2.48 & 3.19 & 2.78 & 3.48 & 1.75 & 1.73 & 2.47 & 5.63 & 2.38 & 7.68 & 2.94 &
 1.89 & 2.69 \\
{\scriptsize\ccode{ij$\to$m:8}} & small & 2.39 & 1.23 & 2.57 & 1.06 & \lowval{0.42} & \lowval{0.33} & 1.00 & 1.47 &
 5.78 & 0.83 & 7.41 & 1.09 & 1.90 & 1.09 \\
 & medium & \lowval{0.61} & \lowval{0.33} & \lowval{0.39} & \lowval{0.28} & \lowval{0.05} & \lowval{0.08} &
 \lowval{0.31} & \lowval{0.22} & 5.85 & \lowval{0.11} & 8.41 & \lowval{0.06} & 2.23 & \lowval{0.12} \\
 & large & \lowval{0.52} & \lowval{0.41} & \lowval{0.25} & \lowval{0.35} & \lowval{0.03} & \lowval{0.06} &
 \lowval{0.18} & \lowval{0.20} & 2.83 & \lowval{0.01} & 8.47 & \lowval{0.01} & 7.36 & \lowval{0.02} \\
\bottomrule
\end{tabular}\end{small}\end{center}
\end{table*}

\paragraph{Setup.}
In principle \poms{} can be used as a standalone C++ library, but all of the benchmarks were run by calling it
from PyTorch as a C++ extension.
We compare against PyTorch (versions 2.7--2.8) on an Apple M4 laptop (CPU only), a laptop with a Ryzen 9 5900HS CPU
and an RTX 3060 GPU, and cloud instances with an A10 and an H100 GPU, with Xeon host CPUs
(Tables \ref{tab: einsum combined2}, \ref{tab: conv combined}, \ref{tab: cg combined} and \ref{tab: gather combined}).
The CPU results are single threaded.
The baseline for the einsum experiments is \texttt{torch.einsum} (with \texttt{opt\_einsum} where available),
for convolutions an unfold based PyTorch implementation, for the Clebsch--Gordan product \texttt{torch.einsum}
with precomputed dense CG coefficients, and for gather operations \texttt{index\_select} and \texttt{index\_add\_}.
Each time is the median over repeated trials within a single run,
for both the forward and the backward pass, and we report the ratio of the baseline time to the \poms{} time.
Cases in which \poms{} runs at less than 70\% of the speed of the baseline (ratios below 0.7) are shown in red.
Since the search for the best variant can take a long time, we restricted the experiments to relatively simple
expressions and capped the search at 120 to 240 seconds.

\paragraph{Results.}
Even for these relatively simple expressions \poms{} has a significant advantage over the baseline in most cases,
in particular for the Clebsch--Gordan products and the mixed expressions combining convolution, gather and
Clebsch--Gordan operations.
For plain einsum expressions (Table \ref{tab: einsum combined2}) the speedup is interesting, but this is really not
the main target
of the library, and other solutions exist for that case.
In particular, we are not trying to compete with tensor contraction libraries designed for contracting over many
tensors
and dozens of indices.
For plain matrix multiplication and batched matrix multiplication \poms{} usually falls back on the corresponding BLAS
calls,
so at best we are close to parity.
The speedups at small sizes partly reflect the overhead of PyTorch's dispatch.
The weakest results are for the backward pass, at large batch sizes, and for some of the expressions
with many operations, consistent with the fact that in the backward computation the layouts are
dictated by the forward one.
The H100 results come from two different cloud instances (see the table captions).

\section{Conclusions}

Our contributions are three-fold.
The conceptual contribution is a uniform generalization of einsum in which convolutions, gather operations
and Clebsch--Gordan products are operators that can be freely combined with each other and with ordinary
contractions in a single expression.
The algorithmic contribution is the dynamic programming approach to optimizing tensor layouts,
combined with an exhaustive search over operation orderings and BLAS substitutions.
The software contribution is the library itself. A free trial version will be made available at
\url{https://intertwiner.ai/einsumpp}.

\section*{AI Usage Disclosure}

The research reported in this paper, including the conception of the generalized einsum formalism and of the
compiler, the design of the experiments and the interpretation of the results, was carried out by the author.
The \poms{} software is largely human written, but AI coding assistants (LLM based) were used for some of the
development, especially for development operations (dev ops) tasks.
AI assistants were also used to help run the benchmarks.

The text of the paper was written by a human. LLM assistance (Anthropic's Claude) was used to refine it,
in particular to correct typos and grammar, to check the mathematical statements and the wording,
to suggest and verify literature references and format the bibliography, and to help with \LaTeX{} formatting.
The LLM was also used to write scripts that typeset the result tables directly from the raw benchmark output files,
so that the numbers in the tables are those produced by the benchmark runs and were not generated by an LLM.
All suggestions were reviewed by the author, who takes responsibility for the content of the paper.

\bibliography{poms}
\bibliographystyle{mlsys2025}

\end{document}